\documentclass[sigconf]{acmart}
\usepackage{multirow}
\usepackage{subcaption}
\usepackage{amsmath, bm}
\copyrightyear{2027}
\acmYear{2027}
\setcopyright{cc}
\setcctype{by}

\begin{document}

\title[Revisiting Self-Attention via Tailored Late-Interaction for Basket Completion]{Revisiting Self-Attention via Tailored Late-Interaction for Basket Completion: Modeling Product Complementarity and Purchase Intent in Retail}


\author{Vincent Auriau}
\orcid{0009-0002-9640-2639}
\correspondingauthor
\affiliation{%
  \institution{Artefact Research Center}
  \city{Paris}
  \country{France}}
\affiliation{%
  \institution{MICS, CentraleSup\'elec Universit\'e Paris-Saclay}
  \city{Gif-sur-Yvette}
  \country{France}}
\email{vincent.auriau@artefact.com}

\author{Michaël Teboul}
\orcid{0009-0001-7406-1733}
\affiliation{%
  \institution{Artefact Research Center}
  \city{Paris}
  \country{France}
}
\email{michael.teboul@artefact.com}

\author{Martin Mo\v{z}ina}
\orcid{0000-0001-6179-7963}
\affiliation{%
  \institution{Fortenova Group}
  \city{Zagreb}
  \country{Croatia}
}
\email{martin.mozina@mercator.si}

\author{Emmanuel Malherbe}
\orcid{0009-0006-0898-6873}
\affiliation{%
  \institution{Artefact Research Center}
  \city{Paris}
  \country{France}}
\email{emmanuel.malherbe@artefact.com}

\renewcommand{\shortauthors}{Auriau et al.}

\begin{abstract}
  In large-scale retail environments involving thousands of products, understanding how products are purchased, in particular if and how they interact together -- through complementarity or substitution -- is critical for assortment optimization, promotion planning, and store layout design. While online and offline transaction logs contain rich implicit signals of consumer behavior, effectively modeling an unordered basket of products remains a challenge due to nested purchase intents and high-dimensional product spaces. In this paper, we propose a novel architecture for basket completion that combines self-attention with a custom loss inspired by late-interaction. Our approach explicitly disentangles distinct purchase intents within a single basket, and does not impose an artificial sequence order. We introduce a tailored architecture, training scheme, and scoring function designed specifically for the set-based structure of transaction data, yielding a model that is both computationally efficient and highly interpretable. 
Extensive evaluations demonstrate that our method achieves state-of-the-art predictive performance on the basket completion task across multiple public benchmarks and a large-scale proprietary retail dataset from Fortenova Group, one of the leading retail company in Southeast Europe.
Furthermore, we provide detailed architectural ablations and show how our learned representations can be interpreted to extract meaningful product clusters, popularity dynamics, and cross-product interactions.
\end{abstract}


\keywords{Representation learning, Self-Attention, Interpretability, Retail}


\maketitle

\section{Introduction}

In retail planning, understanding customer habits and preferences is crucial for deciding which products to offer, at which price, and for anticipating inventory requirements. Beyond effects such as seasonality, novelty or trends, interactions between products play a key role. In particular, complementarity refers to the tendency of a group of products to be purchased together as a bundle, whereas substitution occurs when two products are too similar and satisfy the same customer need, thereby reducing each other’s sales. 
In this work, we operationalize complementarity as an observational co-purchase association, capturing the extent to which pairs of products are frequently purchased together by consumers.
The complexity to capture such weak signals is amplified by the scale of the retail context, where some categories regroup hundreds of different products, and the full catalog includes thousands of products.
In this paper, we propose to capture and model the interaction between products by focusing on the problem of basket completion. With such objective, a first direct application it to recommend products at the checkout stage in online retail platforms. The second benefits are in terms of data visualization for category managers, to understand products interaction and shopping behaviors.

The connection of such problem with language processing, comparing synonyms with similar products and collocations with product complementarity, has led to successful use of neural representation based models to capture such interactions \cite{prod2vec,item2vec,Shopper,AleaCarta}. 
As in natural language, simply leveraging some products vector representations shows clear limits, since they remain agnostic of the purchase context -- which is largely expressed by other products in the basket.
For instance, consider one of the most common products in retail: eggs. If a customer aims at purchasing ingredients for a cake, the complementary products should for instance be flour, yeast and chocolate. In contrast, if the customer intends to prepare an omelet, these eggs are complementary with mushrooms, cheese or salmon. Such context-dependent interactions are difficult to capture with simpler representation learning models and are, on the contrary, precisely what self-attention-based models \cite{clark-etal-2019-bert} aim at characterizing.
Besides, in the context of retail, the baskets are generally of large size and regroup several purchase intents.

In this work, we propose a deep learning model that combines an adapted Transformer architecture with a custom utility function to learn products purchase probabilities. Our model captures the several and different purchase intents that may co-exist within a basket as well as products popularity and relationships. It achieves state-of-the art performances for the basket completion task on several datasets, including a large-scale private dataset from a European retailer. 
Beyond prediction metrics, we further investigated how the components of the self-attention architecture contribute to the model, and what patterns can be interpreted and visualized at each layer.
We show in particular how it can be translated into a measure of products complementarity and popularity effects, as well as purchase intents within shopping baskets.

We summarize our contributions as follows:
{\begin{itemize}
    \item The design of an adapted self-attention-based architecture including a utility function revisiting late-interaction, tailored for basket completion
    \item Experiments on several retail data-set including a large-scale industrial one, showcasing the predictive performances of our model
    \item Interpretation insights of all the model components, such as in terms of interactions between products, and visualizations examples
\end{itemize}

\section{Related Work}
\label{related_work}

\paragraph{Products complementarity with utility models}
A common definition of complementarity and substitution between two products in the economics literature relies on measuring how the demand for one product changes in response to variations in the price of another product, and conversely \cite{hicks1975value, eco_def_2}. While theoretically well grounded, this definition requires to observe such price and demand variations for every pair of products. In retail settings with very large product catalogs, obtaining sufficient observations for all product pairs is often unrealistic. An equivalent definition \cite{wang2023testing} leverages the notion of consumer utility, formally defined as a scalar function that scores a set of products.
Considering that a consumer chooses the basket that maximizes its utility, two products are complementary if purchasing them together increases the utility compared to purchasing either product alone. On the contrary, they are substitutable if the joint purchase decreases the utility.
A classical framework for modeling such latent utility functions is the Random Utility Maximization (RUM) paradigm \cite{manski1977structure}, where the utility is the sum of a deterministic preference component and a stochastic noise term representing unobserved factors and apparent irrationality in consumer behavior. While this framework is largely used for single choices \cite{mcfadden1972conditional,Auriau2024}, its application to baskets of products remains scarce, with the difficulty to scale since the number of possible baskets grows exponentially with the number of available products, and is thus quickly untractable. Therefore, developed approaches usually rely on a restricted number of products or categories \cite{doi:10.1509/jmkr.44.4.595, berry2014structural}.

\paragraph{Neural networks for basket modeling}
A different strand of the literature addresses the complexity of basket modeling through conditional probability estimation using neural networks. In particular, the success of representation learning models in the field of natural language processing has led to multiple adaptations to the retail domain. The continuous bag of words and related embedding approaches \cite{word2vec, mikolov2013distributed}, that reshaped the representation learning landscape, have demonstrated strong performances in large scale recommendation settings \cite{item2vec, ozsoy2016word}. These methods learn meaningful latent representations of the products \cite{triple2vec,AleaCarta,Shopper}, tackling at the same time the lack of structure, the absence of meaningful features and the large size of products catalogs. 
The works cited above aggregate the products representations within a basket is through a sum, or as a weighted sum   \cite{Wang_Hu_Cao_Huang_Lian_Liu_2018}.
The introduction of the Transformer architecture \cite{Vaswani} has led to unprecedented improvements in NLP, with several adaptations for recommendation systems \cite{AttRec,Bert4Rec,petrov2025improving,qin2024intent}.

\paragraph{Products complementarity in neural networks}
Neural network models enable to estimate a product similarity measure through the scalar product or cosine of their product embeddings \cite{steck2024cosine}, which could be intuitively extended to complementarity measure for the right embedding spaces. The models for basket modeling that relies on a single embedding space \cite{AleaCarta, prod2vec} can however be restrictive: the same vector representation would have difficulty to encode both similarity and complementarity relationships between products. In practice, these two notions may capture fundamentally different behaviors, especially in retail: similar products are often substitutes, whereas complementary products tend to be purchased together.
To address this limitation, other approaches \cite{triple2vec} introduce separate embeddings, typically using an input embedding to capture similarity and an output embedding to model complementarity. In principle, disentangling these representations should improve the ability of the model to capture these distinct interaction patterns \cite{bertolotti2024by}. 
To the best of our knowledge, no work provided any adaptation or interpretation of the self-attention in terms of complementarity or substitution effects in retail nor online shopping.

\section{Model}
\label{sec:model}

We detail in this section the architecture and training scheme of SABER, a model based on \textbf{S}elf-\textbf{A}ttention for learning \textbf{B}asket \textbf{E}mbeddings and \textbf{R}epresentations.

\subsection{Unordered Basket Completion Objective}

We consider an ensemble of products $\mathcal{I}$ and a transactions dataset $\mathcal{D}$ composed of observations $(\mathcal{B}, \mathcal{A})$, with $\mathcal{B}$ a basket of purchased products and $\mathcal{A}$ the corresponding assortment. $\mathcal{A}$ being the set of available products at the time of purchase, we have $\mathcal{B} \subset \mathcal{A} \subset \mathcal{I}$. While specifying the assortment at every point in time can be particularly burdensome, it is nevertheless crucial in offline brick-and-mortar retail settings as well as in online retail that involves significant out-of-stock effects. Formally, we write the set $\mathcal{B}$ as:
$$\mathcal{B}=\left\{ i \,\middle|\, i \in \mathcal{I} \right\}$$

Our primary objective is to model the conditional probability distribution $p(\text{purchase }y \mid \mathcal{B}, \mathcal{A})$, which represents the likelihood for a candidate product $y \in \mathcal{A}$ to be added to the basket $\mathcal{B}$. Notably, this objective deliberately focuses on single-basket completion rather than recommending from sequential basket histories. This choice is motivated by the following considerations:
\begin{enumerate}
    \item Leveraging all available training data: Many retail companies operate both online and offline channels. The latter generates massive transaction logs where a significant proportion of baskets are anonymous guest purchases. Furthermore, across both online and offline retail, requiring multi-basket historical sequences forces the removal of all single-visit customers from the training, introducing an undesirable bias.
    \item Alignment with pre-checkout recommendations: Our basket completion objective directly aligns with the standard online retail user journey, where recommendations are presented at the final checkout step once a customer has completed their basket \footnote{https://www.bigcommerce.com/articles/ecommerce/upselling-and-cross-selling/}.
    \item Cold-start recommendations: Relying exclusively on within-basket signals at inference enables recommendations for first-time or guest shoppers for which there is no historical purchases.
    \item Privacy-preserving, identity-free framework: Recommending solely based on the current basket do not require user tracking, historical profile logs, or cross-session identifiers.
\end{enumerate}
Because we do not model inter-basket sequences, our data has no order: checkout items within a basket constitute an inherently permutation-invariant set. Note that in practice, real-world retail logs generally do not exhibit within-basket sequential ordering, would it be for offline receipts or standard open-source online benchmarks (e.g., Journey, Instacart -- see Section \ref{sec:xPs_}).

In practice, the ground-truth marginal purchase probability  is not directly observable in our data. Therefore, we propose to maximize the following leave-one-out quantity:
\begin{equation}
    \label{eq:nll}
\sum_{\mathcal{B} \in \mathcal{D}} \sum_{y\in \mathcal{B}} \log p(\text{purchase }y| \mathcal{B}\backslash y, \mathcal{A})
\end{equation}
Such leave-one-out strategy has proven to be particularly efficient for natural language originally \cite{word2vec,mikolov2013distributed}, where words corresponds to products, and also for product recommendation \cite{AleaCarta, AttRec}.
Although alternative basket subset sampling techniques exist for set-based tasks \cite{xie2022contrastive,Shopper}, in this paper we refrain from changing the sampling strategy and strictly adhere to these leave-one-out baskets $\mathcal{B}\setminus y$. This approach provides key advantages: (i) it avoids the exponential combinatorial cost of enumerating all sub-basket partitions; (ii) the resulting partial basket distribution remains close to true observed basket distributions; and (iii) it closely reflects the online retail journeys where items are recommended at checkout. To ensure rigorous and fair benchmarking, all baseline models in our experiments are adapted to adhere to this identical sampling protocol.

Modeling these purchase probabilities conditioned by a partial basket presents several challenges. One of the main difficulties comes from the combinatorial explosion of the basket space. With large product catalogs, most possible baskets are never observed in the data, even when billions of transactions are available. Additional challenges are intrinsic to the retail setting itself. Basket sizes are highly variable, typically ranging from a single product to more than 50 products. Moreover, a single basket often combines several purchase intents, breakfast, lunch, and dinner for example, making product interactions difficult to disentangle. Finally, purchased products distribution is usually highly imbalanced, with a small number of frequently purchased products coexisting with a long tail of rare products that must also be modeled effectively.

To address these challenges, our proposed architecture is built around two main components:
\begin{itemize}
\item A basket representation function, that transforms a basket $\mathcal{B}$ into a set $\mathcal{E}_{\mathcal{B}}$ of contextualized embeddings;
\item A scoring function, $u(y, \mathcal{E}_\mathcal{B}) \in \mathbb{R}$, that represents the marginal utility for a customer to add product $y$ to a basket $\mathcal{B}$, leveraging its representation $\mathcal{E}_{\mathcal{B}}$.

\end{itemize}

While this paper is written for a retail setting, all the methodology is sufficiently general to be applicable in broader contexts, when ensemble of elements need to be completed, such as recipes completion~\cite{cao2025s2srec2, DECLERCQ20161}, outfit recommendation ~\cite{chen2019pog} or missing symptoms prediction \cite{Chen_Li_Chen_Zhou_Liu_2022}.

\subsection{Self-Attention to Represent Baskets with Contextualized Product Embeddings}
\label{sec:self_attention}

For an input basket $\mathcal{B}$, we first consider the representation $\mathcal{X}_\mathcal{B}$ as the set of the basket products' embeddings:
\begin{equation}
\label{eq:basket}
\mathcal{X}_\mathcal{B}=\left\{ \boldsymbol{x}_i \,\middle|\, i \in \mathcal{B} \right\}
\end{equation}
where each product $i$ is represented by a learned vector $x_i \in \mathbb{R}^d$, with $d \in \mathbb{N}$ the latent space size. Such representation corresponds to an embedding, which is a common practice to model discrete entities (see Section \ref{related_work}).
While some models \cite{item2vec,AleaCarta} directly use them to represent the basket — such as the mean of product embeddings, $\frac{1}{|\mathcal{B}|} \sum_{i \in \mathcal{B}} \boldsymbol{x}_i$, we propose instead to leverage self-attention \cite{Vaswani} and thus learn richer basket representations. This mechanism allows the model to compute a contextualized embedding for each product, explicitly enriched with the other products present in the basket.

In the context of retail or e-commerce, this contextualization can be interpreted as modeling purchase intents, like bread associated to ham and tomatoes for making a sandwich, or bread associated to butter and jam for preparing a breakfast. 
Such purchase intents are expressed by several products and cannot be expressed only by products embeddings $\boldsymbol{x}_i$, that are by nature context-independent. Besides, there can be several intents in the same basket, especially if its size is large. 
Formally, given an product $i$, we compute the interaction weights $a_{i, j} \in [0,1]$ that represents the relevancy of an product $j$ towards $i$ as:
\begin{equation}
\label{eq:attention}
    a_{i,j} = \frac{\exp \left( \frac{1}{\sqrt{d}} (\boldsymbol{W}^{Q} \boldsymbol{x}_i) \cdot (\boldsymbol{W}^{K} \boldsymbol{x}_j)\right)}{\sum_{\boldsymbol{x} \in \mathcal{X}_\mathcal{B}} \exp\left( \frac{1}{\sqrt{d}}(\boldsymbol{W}^{Q} \boldsymbol{x}_i) \cdot (\boldsymbol{W}^{K} 
    \boldsymbol{x}) \right)}
\end{equation}
where $\boldsymbol{x} \cdot \boldsymbol{y} = \boldsymbol{x}^\top \boldsymbol{y}$ is the scalar product of vectors $\boldsymbol{x}, \boldsymbol{y}$, and the learned matrices $\boldsymbol{W}^Q, \boldsymbol{W}^K \in \mathbb{R}^{d \times d}$ serve at mapping an embedding $\boldsymbol{x}$ into two distinct spaces, with the resulting representations $\boldsymbol{W}^Q \boldsymbol{x}, \boldsymbol{W}^K \boldsymbol{x} \in \mathbb{R}^d$ respectively called the query and the key.

Each products $i$'s embedding is updated as $\boldsymbol{z}_{i|\mathcal{B}} \in \mathbb{R}^d$ with the weights $a_{i,j}$, to express their enriched representation given $\mathcal{B}$:
\begin{equation}
    \label{eq:enriched_embedding}
    \boldsymbol{z}_{i|\mathcal{B}}
    = \sum_{j \in \mathcal{B}} a_{i,j} \boldsymbol{x}_j
\end{equation}

Note that compared to more classical formulations of the self-attention \cite{Vaswani}, our self-attention is not multi-headed, which we motivate by the intuition that the relevancy between products is static and unique, and that we confirmed in our ablation study (see Section \ref{sec:ablation}). Moreover, it simplifies the model architecture and its interpretation in terms of products interactions. 
Besides, instead of projecting embeddings $\boldsymbol{x}_j$ into a value representation \cite{Vaswani}, we directly apply a position-wise operation $g$ on $\boldsymbol{z}_{i|\mathcal{B}}$:
\begin{equation}
\label{eq:transformed_embedding}
    \text{g}(\boldsymbol{z}_{i|\mathcal{B}}) = W^2 \, \text{GELU}( W^1 \boldsymbol{z}_{i|\mathcal{B}} + \boldsymbol{b}_1) + \boldsymbol{b}_2 + \boldsymbol{z}_{i|\mathcal{B}}
\end{equation}
which corresponds to a Residual Feed-Forward Network with $W^1\in\mathbb{R}^{h \times d}$, $W^2\in\mathbb{R}^{d \times h}$, $b_1 \in \mathbb{R}^{h}$, $b_2 \in \mathbb{R}^{d}$  and $h \in \mathbb{N}$ is a hyperparameter for the hidden space size. 
One can note that in our case of single-headed self-attention, projecting first vectors $\boldsymbol{x}_j$ in Equation \ref{eq:enriched_embedding} using a value matrix would be redundant with $W^1$. This non-linear operation $g$ allows the model for more complex relations, and projecting the output embedding space helps to learn the final mapping to the next possible product $y \in \mathcal{I}$.

In order to obtain the final basket representation, several aggregation schemes can be considered, ranging from simple averaging to more sophisticated attention-based pooling methods \cite{li2018attention}. However, compressing an entire basket into a single representation can lead to limited expressiveness, especially for large baskets that may reflect multiple user intents. For this reason, rather than relying on a single basket embedding, all products' final representations $g(\boldsymbol{z}_{i|\mathcal{B}})$ are kept to represent the basket $\mathcal{B}$:
$$\mathcal{E}_\mathcal{B}=\left\{ g(\boldsymbol{z}_{i|\mathcal{B}}) \,\middle|\, i \in \mathcal{B} \right\}$$

\subsection{Estimating Next Product Utility Using a Tailored Late-Interaction}

In order to train the model and thus learn meaningful $\mathcal{X}_\mathcal{B}$, $a_{i,j}$ and $\mathcal{E}_\mathcal{B}$ representations, we supervise our model with the basket completion task formulated in Equation \ref{eq:nll}. To do so, we derive a utility function from $\mathcal{E}_\mathcal{B}$.
We consider the value associated with a customer adding product $y$ to a basket $\mathcal{B}$ as the combination of three components: its intrinsic popularity, a price effect and its interaction with the products already present in the basket. Formally, this utility function $u$ is defined as:
\begin{equation}
\label{eq:utility}
    u(y, \mathcal{E}_\mathcal{B}) =  b_y + \beta_y \log r_y + \max_{g \in \mathcal{E}_\mathcal{B}} \boldsymbol{x}_y \cdot \boldsymbol{g}
\end{equation}
with $b_y\in \mathbb{R}$ the product popularity, $r_y$ its price and $\beta_y \in \mathbb{R}$ an product-wise price elasticity to be estimated. These two first terms correspond to a classical marginal utility function \cite{berry1994estimating}, and can typically include additional terms, such as with customer or shop features \cite{Shopper}. Introducing non-linear terms,  such as  piecewise linear structures \cite{tao2022piecewise,auriau2024learning}, is also standard practice \cite{armstrong2010competitive}.

The last term corresponds to the interaction between the product $y$ and the basket $\mathcal{B}$, that we interpret as purely driven by products interactions, independent of their price of popularity. We propose to define it as the maximum pairwise complementarity with any product in $\mathcal{B}$.
This pairwise complementarity is quantified as $\boldsymbol{x}_y \cdot \boldsymbol{g}$, where $\boldsymbol{g}$ is the contextualized embedding of a basket product (Equation \ref{eq:transformed_embedding}), and the scored product $y$ is represented in the same embedding space as basket products (Equation \ref{eq:basket}). The reason for taking the maximum match over the basket is that the basket products may reflect several distinct purchase intents,
each leading to its distinct next plausible product, potentially very different. 
Avoiding a single vector basket representation allows that every basket product and corresponding contextualized embedding can push its own additional products.
One can also consider this expression as a revisited late-interaction from the ColBERT approach in Information Retrieval \cite{khattab2020colbert}, which is a relevance score comparing every query's token  embedding to all document tokens' final representations. The document score is then computed as the sum, over all query tokens, of the maximum similarity obtained across these comparisons. In this late interaction retrieval, all tokens' embeddings of each document are also kept in the corpus index, similarly to the vectors of $\mathcal{E}_\mathcal{B}$ we use to represent the basket $\mathcal{B}$. 
That said, in ColBERT, the query is provided and compared to all the documents to be ranked, whereas in our case, the inputs of the ranking function are, in a sense, reversed: the basket $\mathcal{B}$ is analogous to the query, and the possible next products $i \in \mathcal{I}$ are analogous to the documents in the corpus, which are ranked to their similarity score.

\subsection{Model Estimation with Assortment-Aware Contrastive Learning}
\label{sec:model_estimation}
As described in Equation \ref{eq:nll}, the training objective of our model is to maximize the probability estimation, or equivalently to minimize the negative log-likelihood. To do so, we consider the Bernouilli variable "purchase $y$", in other terms the probability to purchase or not $y$, for each possible next product  $y \in \mathcal{A}\backslash\mathcal{B}$. We derive this probability from the utility function as:
\begin{equation}
p(\text{purchase }y | \mathcal{B}, \mathcal{A}) = \frac{e^{u({y, \mathcal{E}_\mathcal{B})}}}{1+e^{u({y, \mathcal{E}_\mathcal{B})}}} = \sigma\big(u({y, \mathcal{E}_\mathcal{B})}\big)
\end{equation}
where $\sigma$ is the sigmoid function.
Please note that we choose not to estimate the next product as a multinomial variable over $\mathcal{A}\backslash \mathcal{B}$, even though it could be a-posteriori approximated as $\frac{e^{u({y, \mathcal{E}_\mathcal{B})}}}{\sum_{j \in \mathcal{A} \backslash \mathcal{B}}e^{u({j, \mathcal{E}_\mathcal{B})}}}$ after training the model.
This choice is motivated by the fact that our task is not well defined, contrary to language modeling for example. Indeed, the range of products that could actually be chosen as next purchase is intuitively wider than the range of next possible words, and their purchase probability would be systematically penalized under a multinomial next purchase model. Besides, modeling a binary purchase probability $p(\text{purchase }y | \mathcal{B}, \mathcal{A})$ is sufficient for our objective to rank products given a basket, as well as for learning meaningful product embeddings and relevant pairwise product-to-product interactions.

In order to train this model, we convert Equation \ref{eq:nll} into a trainable loss by uniformly fetching some negative samples in $\mathcal{A}\setminus \mathcal{B}$ for each observation of $\mathcal{D}$. This strategy yields uncalibrated logits rather than well-calibrated probabilities. However, since our primary focus is capturing relative interaction signals, these ranking scores are sufficient for our objectives. The Binary Cross-Entropy expressed using these negative samples is then minimized to estimate the model's coefficients:
\begin{multline}
\mathcal{L} = -\sum_{(\mathcal{B}, \mathcal{A})\in\mathcal{D}} \sum_{y_+ \in \mathcal{B}} \Bigl[
\log 
\sigma\Big(u\left( y_+, \mathcal{E}_{\mathcal{B}\backslash y_+}\right) \Big)
\\
+ \sum_{y_- \sim \mathcal{U}(\mathcal{A}\backslash \mathcal{B})}  \log (1 -\sigma\Big(u\left( y_-,\mathcal{E}_{\mathcal{B}\backslash y_+)} \right) \Big) \Bigr]
\end{multline}
where $\mathcal{U}(.)$ is the uniform distribution on a set. This formulation can be seen as analogous to a simplified variant of Noise Contrastive Estimation \cite{gutmann2012noise,mikolov2013distributed}, adapted to the context of retail with an available assortment. Indeed, instead of sampling from the full set of products $\mathcal{I}$ as in a classical contrastive learning, drawing the negative samples from $\mathcal{A}\setminus \mathcal{B}$ enables to penalize only products that were actually not chosen. The number of negative samples $y_-$ drawn from $\mathcal{U}(\mathcal{A}\backslash \mathcal{B})$ is a hyperparameter of the model, generally much lower than $|\mathcal{A}\backslash \mathcal{B}|$ to maintain a computational efficiency. It is important to note that negative sampling

\section{Experiments}
 
In this section, we evaluate our model on the basket completion task.
We compare our approach with several established models from the literature on multiple datasets, including a private dataset from the retail sector. All the code and experiments - except on the industrial dataset - are shared on GitHub \footnote{\href{https://github.com/artefactory/saber/}{https://github.com/artefactory/saber/}}.

\label{sec:xPs_}

\subsection{Datasets Descriptions}
We evaluate the models on three retail datasets, whose key figures are shared in Table \ref{tab:datasets}. The Journey Dataset \cite{journey} provides transactional data from several households over a whole year. The Instacart dataset\footnote{https://www.kaggle.com/datasets/psparks/instacart-market-basket-analysis} is a publicly available benchmark composed of baskets of products purchased online through the Instacart marketplace. In addition, we train and evaluate our models on a proprietary industrial dataset compiled from purchases collected across several supermarkets in Eastern Europe. Compared to publicly available ones, this dataset is of a larger scale with data collected both online and in supermarkets. The dataset provides detailed information about assortment variations over time and across the different stores and the online platform. 
For all datasets, products with very few purchases are filtered out, and when assortment information is unavailable, we assume that all products are offered for sale.

\begin{table}[t]
\caption{General Figures for the different datasets. The industrial dataset has been supplied by the European retail company Fortenova Group.}
\label{tab:datasets}
\centering 
\begin{tabular}{lrrr}
\toprule
Dataset & Journey & Instacart & Industrial \\
\midrule
\# Products & 2\,740 & 14\,689  & $\sim 12\,000$\\
\# Baskets & 132\,908 & 2\,780\,295 & $\sim30\,000\,000$ \\
Avg. basket size & 5.9 & 9.6 & $\sim20.0$ \\
\# Distinct assortments & 1 & 1 & $\sim200\,000$\\
\bottomrule
\end{tabular}
\end{table}

\subsection{Evaluation Protocol}

Models are trained on a randomly selected 80\% subset while the remaining 20\% are used for testing. Details of the preprocessing steps are provided in the codebase to ensure reproducibility.
For the industrial dataset, we simulated a real-world deployment by training the model until a certain date, and evaluating its performance on the ulterior dates. For the the Instacart data-set, we used the official provided train/test split.

\subsection{Metrics}
We evaluate the different models using different ranking metrics: Hit Rate at k $(HR@k)$, Mean Reciprocal Rank $(MRR)$, and Normalized Discounted Cumulative Gain $(NDCG)$. One can note that we made the choice to compute the NDCG metric for all the ranks and to compute the HR with $k=50$, a fairly high value. One reason is that the recommendation problem has many likely next possible products, as explained in Section \ref{sec:model_estimation}, and confirmed by the relatively low metrics values we observe. 
Moreover, we are not only interested in recommending top-k additional products but also in modeling well the complementary products distribution $u(y|\mathcal{B},\mathcal{A})$ to the basket $\mathcal{B}$. In order to account for the different basket sizes, the metrics are averaged over baskets and not directly computed sample-wise. For example the reported MRR is computed as follows:
\begin{equation}
    MRR(\mathcal{D}) = \frac{1}{|\mathcal{D}|}\sum_{\mathcal{B} \in \mathcal{D}} \frac{1}{|\mathcal{B}|} \sum_{y \in \mathcal{B}} \frac{1}{rank\left[u\big(y|\mathcal{B}\backslash \{y\}\big) \right]}
\end{equation}
and equivalently for $HR@k$ and $NDCG$.

\subsection{Compared Models}
We have compared our approach with several state of the art models from the literature. Apart from the first one, all models use embedding representations of the products, ranging from simpler representation of the basket \cite{prod2vec, AleaCarta}, to different self-attention based models that use different modeling and training schemes \cite{AttRec, Bert4Rec, petrov2025improving, qin2024intent}. We remove positional encoding when used. 

\paragraph{ProductPop} A simple baseline that ranks products according to their purchase frequency, normalized by their presence in the store assortment to account for availability bias.

\paragraph{Prod2Vec \cite{prod2vec}} An application of Word2Vec to products and transactions datasets. A noticeable difference is the use of distinct embedding spaces to represent the products and the absence of popularity bias.
No official code being available, we have reimplemented this approach.

\paragraph{AleaCarta \cite{AleaCarta}} A basket-completion model that learns an embedding representation for each product and represents a basket as the averaged embedding of its products. We used the official implementation, available on GitHub.

\paragraph{AttRec \cite{AttRec}} A sequential model based on an adaptive self-attention mechanism for next-product recommendation. 
To adapt this sequential model to sets, we removed positional encodings and slightly modified the training procedure to allow for variable basket sizes. No official code being available, we reimplemented this model, that we also make available.

\paragraph{BERT4Rec \cite{Bert4Rec}.} 
A recommendation system that leverages a bidirectional self-attention model. It uses a masking strategy inspired from Masked Language Models to learn efficient product embeddings with several products being masked during the training. 
We also removed the user-level features. We used the official implementation, available online.

\paragraph{gSASRec \cite{petrov2025improving}} 
This evolution of SASRec \cite{kang2018self} uses a Generalised BinaryCross-Entropy Loss function to mitigate the issue of over confidence of usual Self-Attention recommender systems. The self-attention is conducted with a causal mask and is not bi-directional. We used the implementation of the model available on GitHub.

\paragraph{ICSRec \cite{qin2024intent}.} 
This model splits the different purchased products into different sub sequences, each representing a different purchase intent using the K-means algorithm. The next item is recommended for each sub sequence, using a self-attention with causal mask. The model is trained leveraging constrastive learning, so that similar purchase patterns are clusterized as the same intent.

\subsection{Implementation details}
All experiments are implemented in Python.
For all models, to keep a fair comparison, we use the $Adam$ optimizer with standard $\beta$ parameters and a learning rate set to $10^{-3}$. The number of negative samples was set to $50$. 
The embedding size was fixed at $d=128$ for Instacart and the Industrial dataset, and at $d=64$ for the Journey dataset.
For more details on the hyperparameters, one car refer to the online repository.

\subsection{Experimental Results}

Metrics results on the three datasets are reported in \autoref{tab3}. Our model consistently outperforms the other approaches. In particular, the comparison with AleaCarta \cite{AleaCarta} and Prod2Vec\cite{prod2vec} highlights the benefit of incorporating self-attention mechanisms to model complex interactions within baskets. Contextualizing products representations with their surrounding products, makes the model better at capturing the different purchase intents within a basket. We also see that traditional aggregation schemes, as done by all models except ours and ICSRec, present significantly worse metrics, confirming the importance to disentangle the diversity of purchase intents.
In particular, ICSRec reaches close performances to SABER, particularly on the Hit Rate metric which tends to indicate good performances for recommending the first few products while failing at modeling well its tail of products ranking. 
Finally, we observe that Bert4Rec\cite{Bert4Rec} and gSASRec\cite{petrov2025improving} might be not sufficiently adapted to our retail basket modeling, with only little improvement with the ProductPop baseline. One reason might also be that it uses a relatively complex architecture, with several self-attention layers and heads.

\begin{center}
\begin{table}[t]
\caption{Metrics comparison on the three datasets. For all metrics higher is better and best value is indicated in bold.}\label{tab3}
\setlength{\tabcolsep}{4pt} 
\begin{tabular}{ll|ccc}
\toprule
Dataset & Model & HR@50 $\uparrow$ & MRR $\uparrow$ & NDCG $\uparrow$ \\
\midrule
\multirow{8}{*}{\textbf{InstaCart}} & ProductPop & 0.175 & 0.0386 & 0.151\\
& Prod2Vec & 0.277 & 0.0656 & 0.188 \\
& AleaCarta & 0.317 & 0.0763 & 0.202 \\
& AttRec & 0.277 & 0.0602 & 0.184\\
& BERT4Rec & 0.188 & 0.0398 & 0.154 \\
& gSASRec & 0.241 & 0.0551 & 0.172 \\
& ICSRec & \textbf{0.351} & 0.0741 &  0.195 \\
& SABER & 0.344 & \textbf{0.0843} & \textbf{0.212}\\
\midrule
\multirow{8}{*}{\textbf{Journey}} & ProductPop & 0.162  &0.0442  & 0.160 \\
& Prod2Vec & 0.145 & 0.047 & 0.151 \\
& AleaCarta &0.303  & 0.128 & 0.241 \\
& AttRec & 0.253 & 0.121 & 0.230 \\
& BERT4Rec & 0.174 & 0.0456 & 0.157 \\
& gSASRec & 0.176 & 0.0558 &  0.172\\
& ICSRec & 0.308 & 0.099 & 0.206 \\
& SABER & \textbf{0.310} & \textbf{0.134} & \textbf{0.247} \\
\midrule
& ProductPop & 0.163  & 0.035 & 0.149 \\
& Prod2Vec & 0.170 & 0.039 & 0.150 \\
 & AleaCarta & 0.226 & 0.054 & 0.172  \\
\textbf{Industrial} & AttRec & 0.213 & 0.048 & 0.168 \\
\textbf{Dataset} & BERT4Rec & 0.172 & 0.041 & 0.153 \\
& gSASRec & 0.192 &  0.046 & 0.161  \\
& ICSRec & 0.244 & 0.051 & 0.169 \\
& SABER & \textbf{0.258} & \textbf{0.067} & \textbf{0.189} \\
\bottomrule
\end{tabular}
\end{table}
\end{center}

\subsection{Computational costs}
In table \ref{tab:times} we provide the computational time at training and inference for SABER, ICSRec and AttRec, which are indicative values and would vary among epochs and infrastructures.
It is worth noting that the use of self-attention (ICSRec, SABER) increases the computational cost of both training and inference compared with simpler embedding-based models (AttRec). However, thanks to its lightweight architecture, SABER limits this additional cost to approximately 10\% on GPUs compared with AleaCarta. In contrast, ICSRec relies on a K-means clustering step, which substantially increases training time. For larger datasets, such as Instacart and the industrial dataset (not displayed for confidentiality reasons), training ICSRec is approximately five times slower. 

\begin{center}
\begin{table}[t]
\caption{Indicative Training and inference time on our GPU server.}\label{tab:times}
\setlength{\tabcolsep}{4pt} 
\begin{tabular}{ll|cc}
\toprule
 &  & Training  & Inference  \\
Dataset & Model & (one epoch) & (256 baskets) \\
\midrule
\multirow{4}{*}{\textbf{InstaCart}} & AleaCarta & $\sim$30 min & $\sim$25 ms  \\
& AttRec & $\sim$30 min & $\sim$28 ms \\
& ICSRec & $\sim$151 min &  $\sim$65 ms \\
& SABER & $\sim$29 min & $\sim$30 ms \\
\midrule
\multirow{4}{*}{\textbf{Journey}}
& AleaCarta & $\sim$38 s & $\sim$12 ms  \\
& AttRec & $\sim$40 s & $\sim$13 ms \\
& ICSRec & $\sim$50 s &  $\sim$12 ms \\
& SABER & $\sim$45 s & $\sim$16 ms \\
\bottomrule
\end{tabular}
\end{table}
\end{center}

\begin{figure*}[h!]
    \centering
    \includegraphics[width=1.05\textwidth]{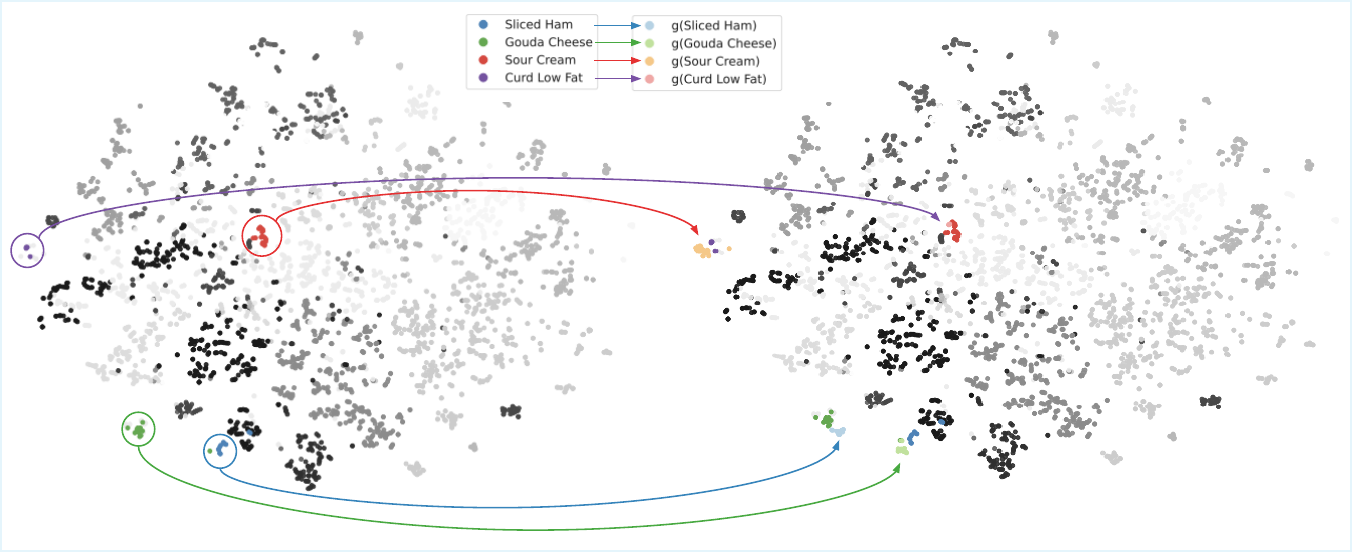}
    \caption{t-SNE visualization of products embeddings $\bm{x}_i$ (left) and trnasformed products embeddings $g(\bm{x}_i)$ (right). The arrows maps the embeddings $\bm{x}_i$ to their transformed embeddings ($g(\bm{x}_i)$) for four selected categories. Complementary products (e.g., \textit{sliced ham} and \textit{gouda cheese}) are distant in the original space (left) but become aligned across $g(\bm{x}_i)$ (right). Other products are colored according to their category, on a gray scale.}
    \label{fig:tsne}
\end{figure*}

\section{Model Interpretation and Visualizations}
In this section, we present several interpretability results aimed at providing qualitative insights into the representations and interaction
patterns learned by the model.
We start by an ablation study to justify and quantify our model architecture and training.

\subsection{Ablation Study}
\label{sec:ablation}
In order to validate our design choices described in Section \ref{sec:model}, we conducted an ablation study on the Instacart data-set, following the same protocol as described above. We display in Table \ref{tab:ablation} the results, were we grouped the unitary design changes by category: variations in Self-Attention block (Section \ref{sec:self_attention}); variations in utility function (Equation \ref{eq:utility}); variations in contrastive learning (Section \ref{sec:model_estimation}).  We describe below our main findings that we expect to generally apply well to similar data, typically in retail.
Full experimental results are reported in the online repository.
\paragraph{Layers and Heads}
Our results indicates that deeper architectures with multi-head and several self-attention layers are not needed in our retail setup, and decrease the predictive performances. One reason might be the limited data size and complexity patterns between products compared to natural language, for instance. Note that such result simplify the interpretation of the self-attention weights $a_{i,j}$, since it is computed once in our final architecture.
\label{sec:value}
\paragraph{Value Matrix} Usual self-attention use a value matrix, leading to $z_{i|\mathcal{B}} = \sum_{x_j \in \mathcal{X}_{\mathcal{B}}} a_{i, j} W^V x_j$ with $W^V \in \mathbb{R}^{d \times d}$. Results indicate that such value matrix leads to equivalent or worse predictive performances, confirming our intuition that it is redundant with operation $g$.
\paragraph{Late-Interaction for Basket completion} We see it is a relevant utility formulation, with a significant drop in terms of metrics when the term is replaced by an averaged dot products, i.e. $u(y, \mathcal{E}_\mathcal{B}) =  b_y + \beta_y \log r_y + \frac{1}{|\mathcal{B}|}\sum_{g \in \mathcal{E}_\mathcal{B}} \boldsymbol{x}_y \cdot \boldsymbol{g}$. Moreover, self-attention interpretation is very different when coupled with our revisited late-interaction term, as we illustrate in Figure \ref{fig:attention_matrix_late_vs_avg}. We indeed observe an non-self bias effect when the utility is expressed with averaged dot products: the diagonal is indeed low, meaning $\boldsymbol{z}_{i|\mathcal{B}}$ (Equation \ref{eq:enriched_embedding}) lost the information of its item $i$ -- note that there is no residual connection after self-attention. To understand products complementarity appears then difficult: for instance, wines takes importance $a_{i,j}$ only when coupled to flour, and reciprocally. In particular, wines do not seem to attend to each other at all.
\paragraph{Negative Sampling}
While the choice to use negative sampling is first motivated for computational tractability, it also has an impact on predictive performance. We compared different strategies, with varying number of negative samples (10, 50, 250) as well as two probability distributions ($\mathcal{U}$, $\mathcal{F}$) for choosing each negative sample at each training step. The uniform distribution, $\mathcal{U}$ gives the same probability for each product to be chosen  while the frequency-based distribution, $\mathcal{F}$ correlates this probability with the products's frequency of appearance in the dataset. Intuitively, we expect that sampling with $\mathcal{F}$ do not penalize enough the non-choice of infrequent products.

\begin{center}
\begin{table}
\caption{Metrics results of the ablation study, computed on Instacart data-set, with the model described in Section \ref{sec:model} in the top.}\label{tab:ablation}
\begin{tabular}{l|ccc}
\toprule
Configuration & HR@50 $\uparrow$ & MRR $\uparrow$ & NDCG $\uparrow$ \\
\midrule
 \textbf{Full Architecture} &  \multirow{3}{*}{\textbf{0.344}} & \multirow{3}{*}{\textbf{0.0843}} & \multirow{3}{*}{\textbf{0.212}} \\
 1 Head - 1 Layer, 50 NS $\sim \mathcal{U}$, &  & & \\
 Maximum: $\max_{g \in \mathcal{E}_\mathcal{B}} \boldsymbol{x}_y \cdot \boldsymbol{g}$ & & & \\
 \midrule
\textbf{Self-Attention }& & & \\
w/o Self-Attention & 0.317 & 0.0763 & 0.202 \\
w/ Value Matrix & 0.329 & 0.0812 & 0.208 \\
w/ residual attention (Eq.\ref{eq:enriched_embedding}): &  \multirow{2}{*}{0.304} &  \multirow{2}{*}{0.0712} & \multirow{2}{*}{0.197} \\
\hspace{2mm} $\boldsymbol{z}_{i|\mathcal{B}}
    = \sum_{j \in \mathcal{B}} a_{i,j} \boldsymbol{x}_j + x_i$ &  &  & \\
4 Heads - 1 Layer & 0.342 &0.0832  & 0.211\\
1 Head - 2 Layers & 0.340 & 0.0829  & 0.210\\
1 Head - 4 Layers & 0.321 &  0.0788 & 0.203 \\
\midrule
\textbf{Utility function} (Eq. \ref{eq:utility})& & & \\
Average: $\frac{1}{|\mathcal{B}|}\sum_{g \in \mathcal{E}_\mathcal{B}} \boldsymbol{x}_y \cdot \boldsymbol{g}$ & 0.318  & 0.0749 & 0.200\\
w/o Popularity term $b_y$ & 0.281 & 0.0627 & 0.188 \\
\midrule
\textbf{Negative Sampling}& & & \\
 10 NS $\sim \mathcal{U}$ & 0.334 & 0.0803 & 0.202 \\
250 NS $\sim$ $\mathcal{U}$  &  0.333 & 0.0801 & 0.203 \\
50 NS $\sim \mathcal{F}$  & 0.270 & 0.0580 & 0.171 \\
\bottomrule
\end{tabular}
\end{table}
\end{center}

\begin{figure}[htpb]
    \centering\includegraphics[width=.7\linewidth]{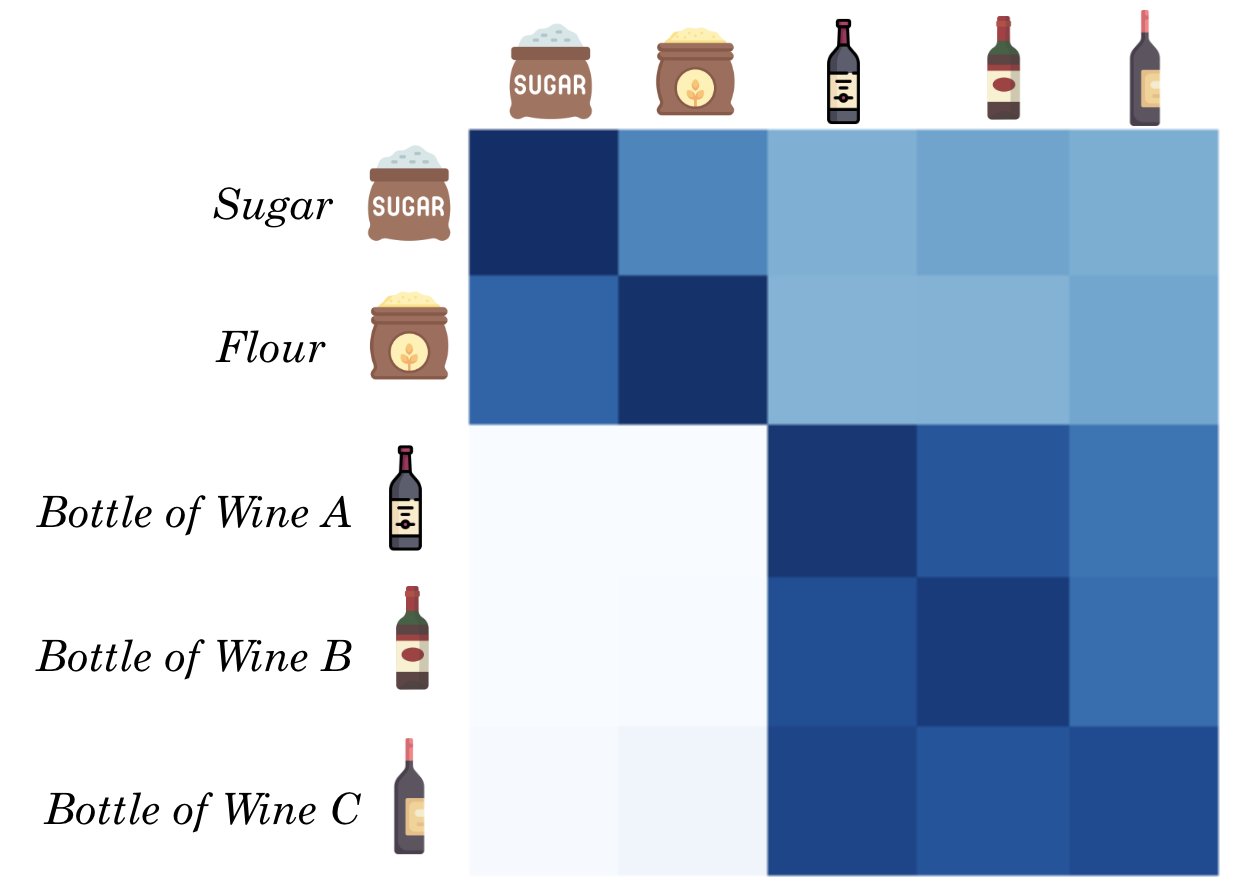}
    
    \vspace{1em}\centering\includegraphics[width=.7\linewidth]
    {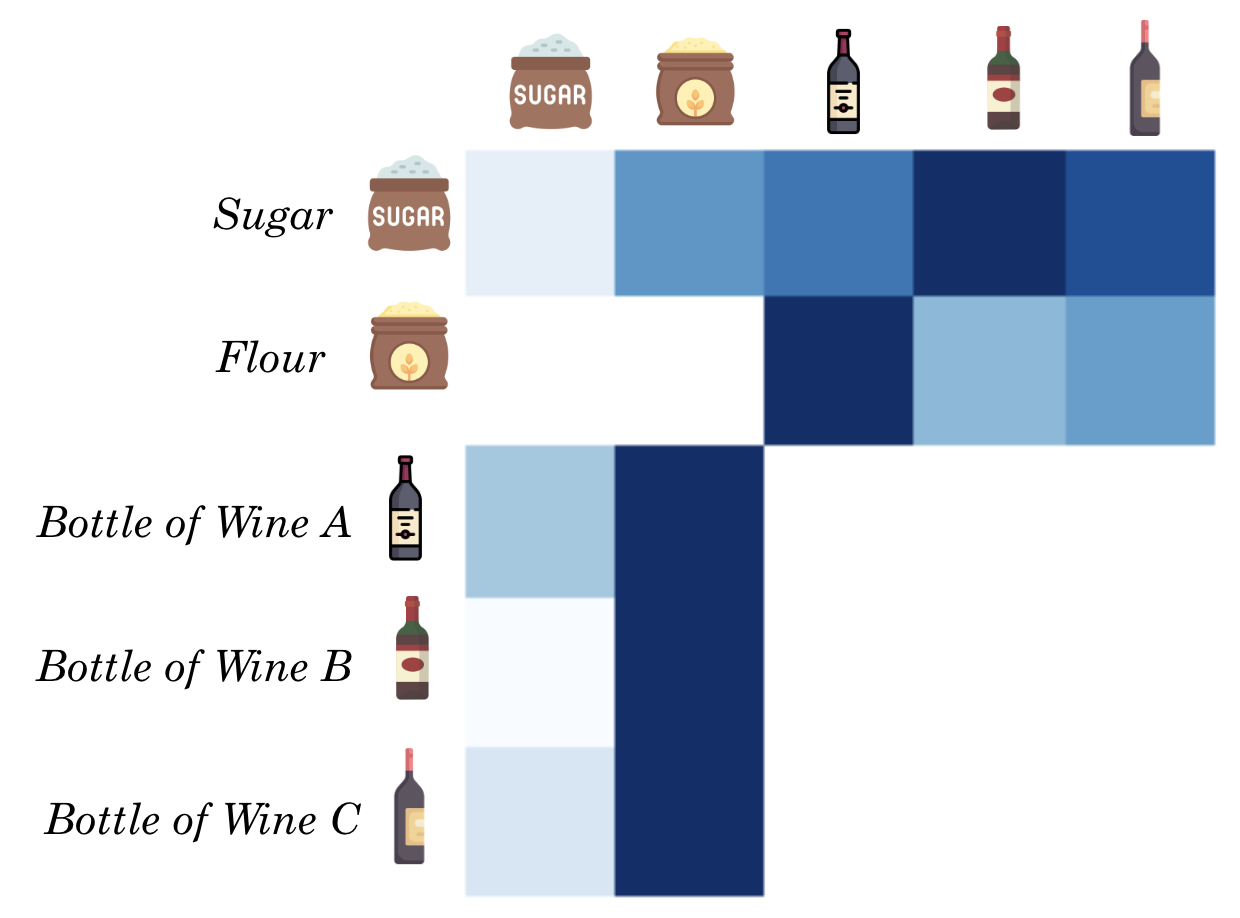}
    \caption{Self-attention weights $a_{i,j}$ for the same basket, with two models of the ablation study: on the top is the Full architecture with the revisited late-interation, on the bottom is without late-interaction, and average dot products as interaction term $\frac{1}{|\mathcal{B}|}\sum_{g \in \mathcal{E}_\mathcal{B}} \boldsymbol{x}_y \cdot \boldsymbol{g}$.}
    \label{fig:attention_matrix_late_vs_avg}
\end{figure}

\subsection{Products Embedding space}

In the left-hand side of Figure \ref{fig:tsne} are displayed the 2D projections of the products' embeddings $\boldsymbol{x}_i, i \in \mathcal{I}$ (Equation \ref{eq:basket}). One sees that products from the same family are close to each other since they are close in terms of similarity, confirming visually the relevancy of learned embeddings -- note that the model does not have the information about product category. 
On the right-hand side are presented the same projections for the transformed embedding $g(\boldsymbol{x}_i)$ (Equation \ref{eq:transformed_embedding} for a single-item basket). We illustrated the links between raw product embeddings $\boldsymbol{x}_i$ and their corresponding $g(x_i)$ for the products of four categories: hams, gouda cheeses, sour creams and curds. One can visualize that these mapped embedding are close to their respective complementary family, such as gouda cheeses and hams. Such alignment between the embeddings $x_i$ from one family with the mapped embeddings $g(x_j)$ of the complementary family illustrates the role of the function $g$ that acts like a bridge in the embedding space.

\label{sec:complementarity}

\subsection{Products Similarity and Complementarity  }

In order to compute the similarity between two products $i, j$, we use the classical cosine similarity in original embedding space $\boldsymbol{x}$:
\begin{equation}
\label{eq:similarity}
\forall i, j\in \mathcal{I}, \, \, \,
sim(i, j) = \frac{\boldsymbol{x}_i \cdot \boldsymbol{x}_j}{||\boldsymbol{x}_i||_2 ||\boldsymbol{x}_j||_2}
\end{equation}
We define similarly the complementarity as the cosine between the $\boldsymbol{x}$ and $g(\boldsymbol{x})$ space, which can also be interpreted as the normalized utility increase between adding $i$ to a basket containing $j$ and adding $i$ to an empty basket:
\begin{align}
\label{eq:complemetarity}
\forall i, j\in \mathcal{I}, \, \, \,
    Comp(i\mid j) & = \frac{\boldsymbol{x}_i \cdot g(\boldsymbol{x}_j)}{||\boldsymbol{x}_i||_2 ||g(\boldsymbol{x}_j)||_2}
    \nonumber
    \\
    & =  \frac{u(i, \mathcal{E}_{\mathcal{B}=\left\{j\right\}}) - u(i, \mathcal{E}_{\mathcal{B}=\emptyset})}{\| \boldsymbol{x}_i \|_2 {\| g(\boldsymbol{x}_j) \|_2}}
\end{align}
\autoref{tab4} provides a qualitative check using ``UHT Cow Milk'': other milks rank as the most similar products, while breakfast items are the most complementary.

\begin{table}[t]
\centering
\caption{Top-10 products in terms of similarity (Equation \ref{eq:similarity}) and in terms of complementarity (Equation \ref{eq:complemetarity}) for the \textbf{UHT Cow Milk}. Brands are anonymized, products with same brand are indicated, "other" designates brands that appear only once.}
\label{tab4}
\small
\begin{tabular}{cll}
\toprule
\textbf{Rank} & \textbf{Similar products} & \textbf{Complements products } \\
\midrule
1  & UHT Milk, Brand A & Cocoa Powder, Brand B \\
2  & UHT Milk (other)   & Cocoa Powder (other) \\
3  & UHT Milk, Brand C    & Plain Yoghurt, Brand A \\
4  & UHT Milk (other)    & Ground Coffee (other) \\
5  & UHT Milk, Brand C    & Instant Coffee, Brand B \\
6  & Fresh Milk, Brand A  & Kids Cereals, Brand B \\
7  & UHT Milk, Brand A    & Kids Cereals (other)\\
8  & Milk Desert (other)   & Kids Cereals, Brand B\\
9  & Fresh Milk, Brand A  & Corn Flakes (other) \\
10 & UHT Milk wo lactose, Brand A  & Plain Yoghurt, Brand A \\
\bottomrule
\end{tabular}
\end{table}
\begin{figure}
    \centering
    \includegraphics[width=1.\linewidth]{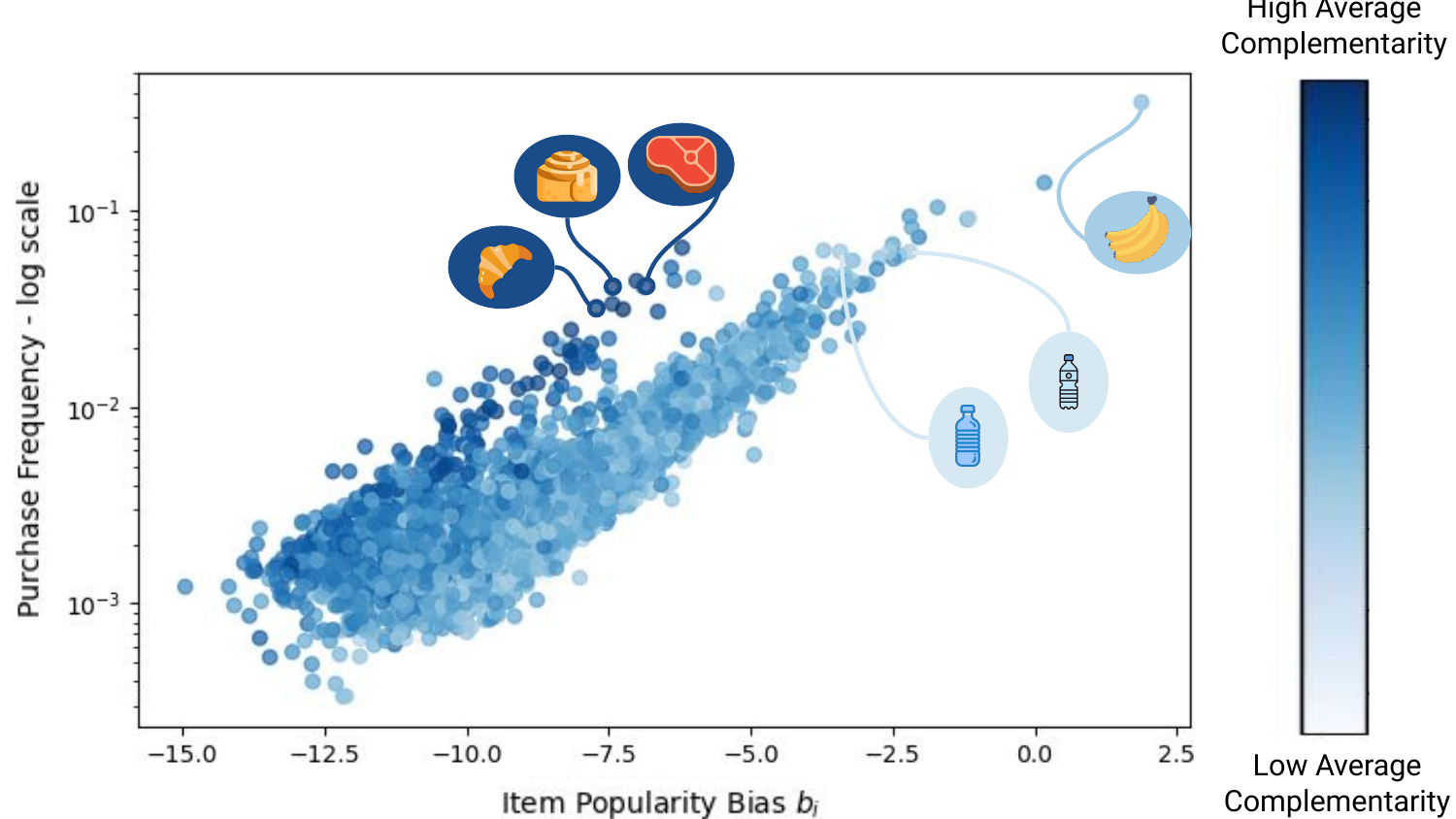}
    \caption{Products purchase frequency with respect to their learned popularity bias $b_y$, after training on the industrial data-set. Each product is colored by their averaged complementarity score $\frac{1}{|\mathcal{I}|} \sum_{i\in \mathcal{I}, i \neq j} Comp(i|j)$.}
    \label{fig:pop}
\end{figure}
\subsection{Popularity Term Correlation with Empirical Popularity}

When modeling the probability to purchase a given product $y$, Equation \ref{eq:utility} provides two meaningful signals: the intrinsic popularity $b_y$ of the product when sold alone and its complementarity with the other products. 
As illustrated in \autoref{fig:pop}, the former quantity strongly correlates with the empirical purchase frequencies, which explains its importance observed in Table \ref{tab:ablation}. Moreover, we observe that among products with similar purchase frequencies, those that are typically purchased alongside many complementary products, such as pastries or meat, tend to exhibit lower popularity biases but higher complementarity scores. On the contrary, more neutral or standalone products, such as bottled water, generally display higher popularity biases and weaker interaction effects. 

\subsection{Self-Attention with Revisited Late-Interaction clusterizes purchase intents}

\begin{figure}[t!]
\centering\includegraphics[width=1.\linewidth]{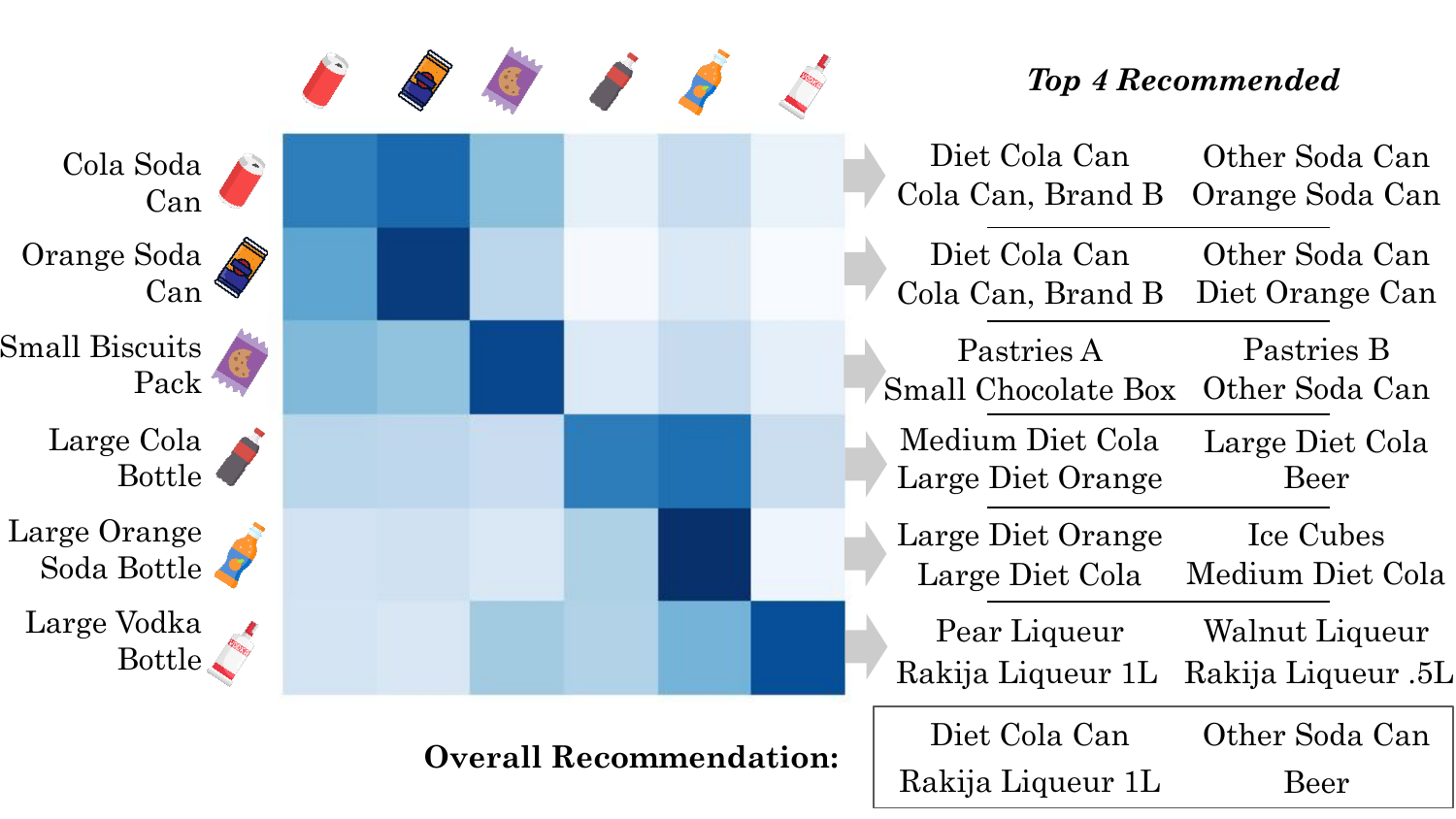}
    
    \vspace{1em}\centering\includegraphics[width=1.\linewidth]
    {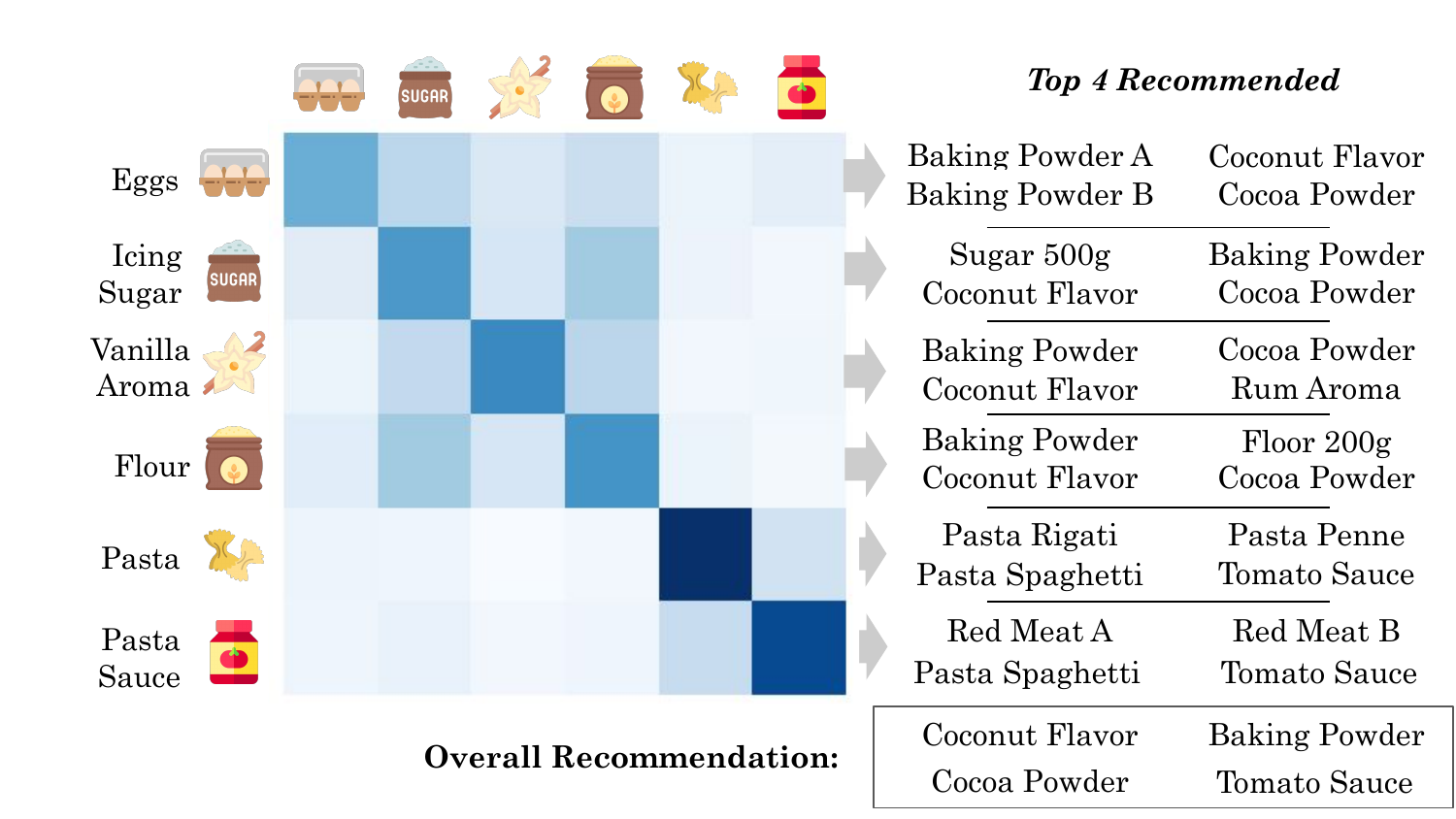}
    \caption{Examples of attention matrices $a_{i,j}$ for two selected baskets, after training on the industrial data-set. For each, two distinct purchase intents can be observed through clusters of weights: small-format beverages for snacking versus large bottles for partying (top); ingredients for baking versus for pasta dish (bottom). These purchase intents are confirmed by products with top $\boldsymbol{x}_y \cdot \boldsymbol{g}$ values on the right for each product, also illustrating our formulation of utility in Equation \ref{eq:utility}.}
    \label{fig:attention_matrix}
\end{figure}

The self-attention mechanism allows the model to assign importance weights $a_{i,j}$ to the products within a basket (Equation \ref{eq:attention}). These weights reflect how relevant the product $j$ is to the product $i$ when purchased together, which we can interpret in terms of products interactions.
Two illustrative baskets $\mathcal{B}$ are presented in \autoref{fig:attention_matrix}, where we observe clear clusters emerging from the $a_{i, j}$ weights: In the top example, the model forms a clustering for related products that are mainly close in packaging format or size. In the bottom example, ingredients commonly associated with baking a cake strongly attend to one another, while largely ignoring a separate cluster composed of pasta products and sauces. Finally, for each updated embedding $g(z_{i|\mathcal{B}})$ we show the top recommended products by the late interaction term $\max_{g \in \mathcal{E}_\mathcal{B}} \boldsymbol{x}_y \cdot \boldsymbol{g}$. 
First, it shows that while the standalone representation of eggs recommends products such as bread or pork meat, the contextualized representation instead recommends baking ingredients, in line with the other products present in the basket.
Second, it confirms that each contextualized product recommend different products, related to its own inferred purchase intent, thus illustrating our revisited late-interaction mechanism. 

\section{Conclusion}

We presented a self-attention based model specifically designed to capture products interactions in retail, with a custom utility function based on a revisited late-interaction term to disentangle different purchase intents. The model demonstrates state-of-the-art performances for predicting the next product to be purchased on several retail datasets, including a large scale industrial one. Beyond predictive performance, we demonstrated how the different components of the model can be interpreted through several illustrative examples, from products' embeddings to self-attention to non-linear mapping. In particular, the model can be leveraged in order to estimate similarity and complementarity patterns between pairs of products, demonstrating how self-attention coupled with our revisited late-interaction brings model interpretability. 
Such patterns and visualizations can be leveraged to help retail category managers in making decisions such as pricing, the choice of assortments structure or the design of effective promotional strategies.
In our future work, we plan to further investigate how to better integrate assortment information in our model, since it is now only used for negative sampling. We expect that incorporating it directly as an input to the model could yield additional improvements, both in predictive performance and in the interpretation of substitution effects. 

\section*{Ethical Considerations}
One of the main ethical considerations when working on recommender systems is finding a balance between helping customers and encouraging unnecessary consumption. In the context of basket completion, predicting missing products can help customers identify items they may have forgotten to purchase, rather than simply suggesting additional products to increase the size of their basket. However, beyond the recommender itself, the way recommendations are presented on the website should also be carefully designed to respect customer autonomy and avoid overly persuasive purchasing strategies. Moreover, while the model recommends a consumer most probable pick, other commercial objectives may lead to recommend other products, but such decision are not linked to the model or this work. Finally, this work deliberately relies on anonymous data, both for the concatenation of online and offline information and for privacy considerations. In particular, the model does not require access to customers' characteristics nor historical purchases, meaning that large databases of individual purchase histories are not necessary for its operation. This design choice limits the amount of potentially sensitive information that needs to be collected and stored, thereby reducing the associated privacy risks.
\bibliographystyle{ACM-Reference-Format}
\balance
\bibliography{sample-base}

\appendix

\end{document}